\documentclass{ifacconf}

\usepackage{graphicx}      
\usepackage{natbib}        

\usepackage{amsmath,booktabs}
\DeclareGraphicsExtensions{.pdf,.png,.jpg}
\graphicspath{{figs/}{}}
\begin{document}
\begin{frontmatter}

\title{Agentic Interdependency Discovery with Bayesian Feedback for Railway Drainage Management} 


\author[ucl]{Sho Okazaki} 
\author[ucl]{Manu Sasidharan} 
\author[nr]{Matthew Hamer}
\author[ucl]{Carmine Galasso}

\address[ucl]{University College London, 
   Gower Street, London WC1E 6BT, UK (e-mail: sho.okazaki.25@ucl.ac.uk).}
\address[nr]{Network Rail, The Quadrant, Elder Gate, Milton Keynes, Bucks, MK9 1EN, UK}

\begin{abstract}                
Infrastructure assets are often managed separately despite their interdependencies. Knowledge of how they interact is scattered across engineering manuals and inspection records. We combine a large language model with hierarchical Bayesian inference to identify and test relationships between railway drainage assets. Using one manual, the model proposed five hypotheses in advance or sequentially with Bayesian feedback. Across 26,143 assets in Great Britain, the agentic approach improved the log score for masked grades by 15.40 nats per 1,000 assets over batch selection. A conversational agent lets engineers ask why a relationship was selected and examine the supporting evidence.
\end{abstract}


\end{frontmatter}

\section{Introduction}

Railway track and drainage systems are often managed separately, although inadequate drainage can weaken the ground supporting the track. \citet{pan2026railway,pan2025incorporating} incorporated general drainage condition into track performance predictions. \citet{okazaki2026hierarchical} developed a hierarchical Bayesian network to model the contribution of different drainage components to track deterioration. However, these assessments rely on inspection records that are often incomplete. Engineers therefore need to know when the condition of one drainage asset can inform the assessment of another.

For example, consider a track section with an ungraded chamber and five pipes, only one of which is in poor condition. The section average is the same whether the poor pipe discharges into the chamber or drains a separate area. The asset register identifies connections, while the drainage manual describes processes such as siltation in pipes and chambers \citep{networkrail2018drainage}. Engineers must judge which mechanisms apply to a given connection and whether the pipe grade helps assess the chamber.

Large language models (LLMs) can propose and criticise statistical models \citep{li2024automated} and revise hypotheses using published evidence and prediction errors \citep{liu2025literature}. Recent studies have coupled hypothesis generation with experimental evaluation \citep{guptaexperigen} and Bayesian model comparison \citep{yuh2026bayesian}. However, an LLM can offer a plausible explanation that goes beyond the cited passage. To judge whether to rely on it, engineers need to distinguish what the manual states from what the LLM infers and assess the uncertainty in the statistical evidence.

We propose an agentic framework for identifying and reviewing interdependencies between railway drainage assets. First, an LLM extracts descriptions of potential mechanisms from the manual and proposes predictive relationships between connected assets. A hierarchical Bayesian model evaluates each proposal against inspection records and guides the next choice. Second, engineers can ask a query agent in natural language why a relationship was selected and trace its answer to the recorded validation score and any verified manual references. We evaluate whether Bayesian feedback improves the reconstruction of masked grades and demonstrate the engineering review.

\section{Method}
\label{sec:method}

\begin{figure*}[!ht]
\centering
\includegraphics[width=0.85\textwidth]{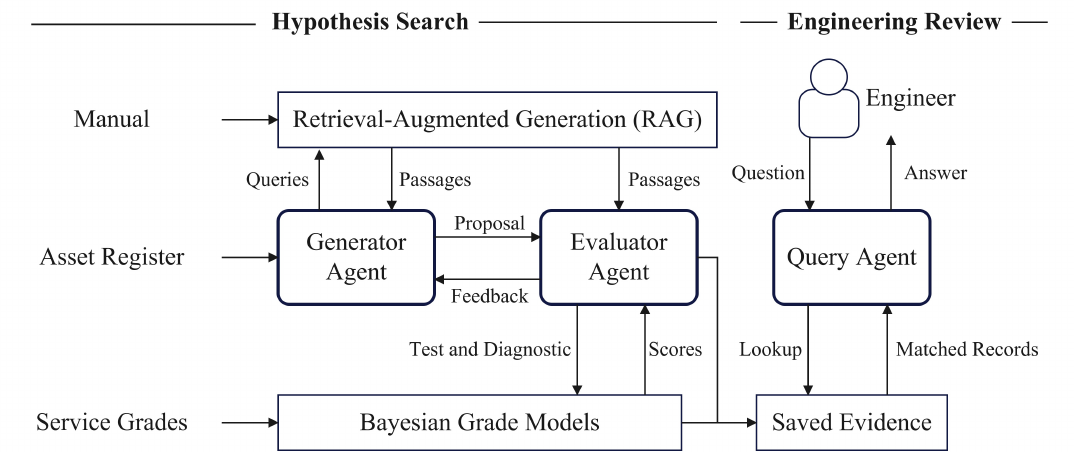}
\caption{Proposed framework. The generator and evaluator agents select relationships from registered connections. A query agent retrieves records for engineering review.}
\label{fig:framework}
\end{figure*}

\subsection{Overview of the proposed framework}

Fig.~\ref{fig:framework} illustrates the proposed framework, which consists of two stages, hypothesis search and engineering review. Three LLM-based agents perform distinct roles. The generator agent proposes interdependencies between connected drainage assets using information from the asset register and engineering manual using retrieval-augmented generation (RAG). The evaluator agent assesses each hypothesis using a hierarchical Bayesian model and provides feedback to guide subsequent proposals.

The framework stores the hypotheses, statistical results and supporting references for engineering review. The query agent retrieves these records in response to natural language questions, allowing engineers to examine the reasoning and evidence behind each proposed interdependency.

\subsection{Formulation and review of hypotheses}

Each hypothesis $h=(s,t,d)$ specifies a source type $s$, a target type $t$ and the relative position $d$ of the source, which may be upstream, downstream or on both sides. Reversing the source and target changes the prediction task while preserving the physical connection.

The generator agent receives a list of eligible hypotheses based on registered connections (Fig.~\ref{fig:framework}). It shortlists up to two untested candidates and proposes one for testing, specifying a mechanism, the expected sign of the association and an observation that would weaken the explanation.

With RAG, the generator also receives summaries of possible mechanisms, competing explanations and documentary support, prepared without access to predictive scores. It queries the manual for each shortlisted candidate before selecting one. A second search provides the evaluator with passages on alternative explanations, where available.

We verify quotations against the manual and distinguish direct support, background information and hypotheses based solely on engineering judgement. The manual informs hypothesis selection but does not determine the regression coefficients. The evaluator selects a diagnostic, such as excluding the largest spatial group from validation, before seeing the scores.

\subsection{Bayesian assessment of a proposed relationship}

Building on the component representation of \citet{okazaki2026hierarchical}, we model repeated service grades for each physical asset. Let $y_{ig}$ denote the number of registrations of grade $g$ for asset $i$, and let $n_i=\sum_{g=1}^{5}y_{ig}$. The distribution of the vector $\mathbf{y}_i$ is given by
\begin{equation}
 \mathbf{y}_i\mid n_i,\mathbf{p}_i,\kappa_{t_i}
 \sim \mathrm{Dirichlet\text{-}multinomial}
       (n_i,\kappa_{t_i}\mathbf{p}_i),
 \label{eq:dm}
\end{equation}
where $\mathbf{p}_i$ gives the mean grade probabilities and $\kappa_{t_i}$ controls variation between assets of type $t_i$. We partially pool the type-specific intercepts and log concentrations. The baseline model $M_0$ uses component attributes and environmental conditions without neighbouring grades.

Service grades 4 and 5 indicate severe deterioration in drainage functionality \citep{okazaki2026machine}. For each graded source asset $j$, we therefore calculate the proportion $q_j=(y_{j4}+y_{j5})/n_j$ of poor grades. Let $C_{ih}$ be the mean of $q_j$ over the distinct connected sources specified by $h$. We also calculate $L_{ih}$, the corresponding section mean for the source type, including the connected assets. In the five-pipe example, if each pipe has one grade and the chamber connects only to the poor pipe, $L_{ih}=0.2$ and $C_{ih}=1$.

For grades $g=4,5$, the model incorporating the connection is
\begin{equation}
 \log\frac{p_{ig}}{p_{i2}}=
 \eta_{ig}+\beta_h\widetilde{L}_{ih}
 +\gamma_h\widetilde{(C-L)}_{ih},
 \label{eq:contrast}
\end{equation}
where $\eta_{ig}$ is the baseline linear predictor and the tilde denotes centring on eligible training assets. Grade~2 is the reference. The other logits retain their baseline form. We assign independent $N(0,2^2)$ priors to the additional coefficients. A local model sets $\gamma_h=0$. Comparing these models tests whether the deviation of connected grades from the local mean provides additional information.

\begin{figure*}[!ht]
\centering
\includegraphics[width=\textwidth]{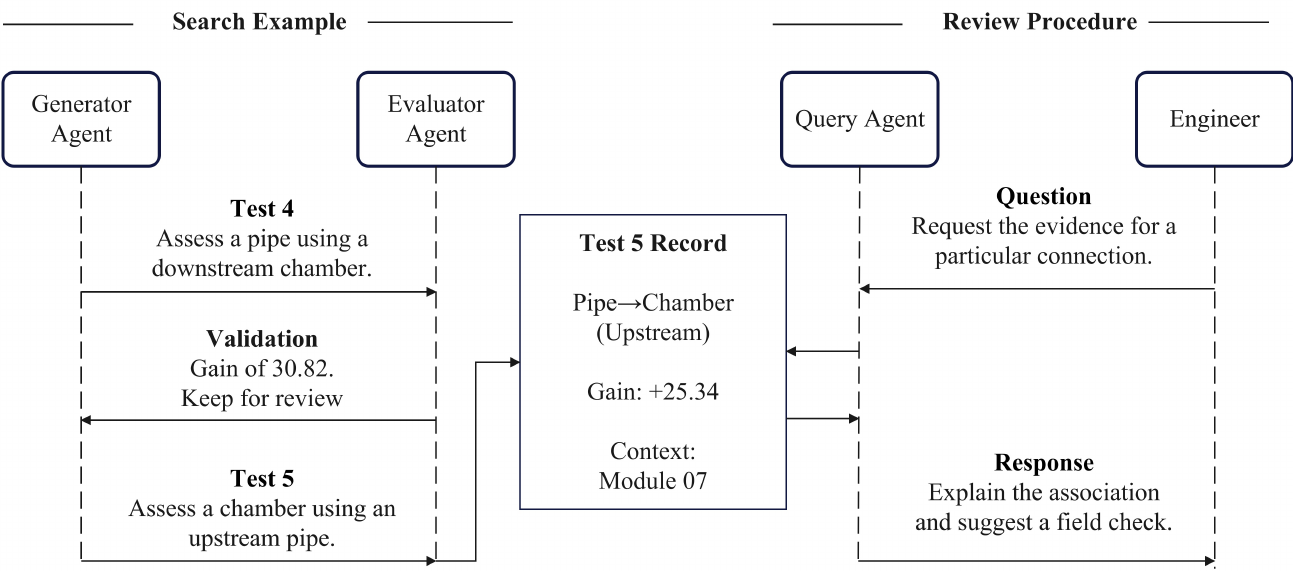}
\caption{Tests~4 and~5 of the Agentic search with the manual. Gains are relative to the local model in nats per 1,000 eligible targets in internal validation.}
\label{fig:trace}
\end{figure*}

\subsection{Feedback and final selection}

We use spatial validation to evaluate each hypothesis. Let $\ell_{ih}$ and $\ell_{i0}$ denote the log predictive probabilities of the observed count vector under the proposed model and $M_0$, respectively. For the set $\mathcal{A}_h$ of targets with the required source grades, the overall gain is
\begin{equation}
 G_h=\frac{1{,}000}{N}\sum_{i\in\mathcal{A}_h}
             (\ell_{ih}-\ell_{i0}),
 \label{eq:gain}
\end{equation}
where $N$ includes all validation targets. Targets without the required records retain the baseline prediction. This distinguishes the gain on applicable assets from the gain across the network.

In the agentic strategy, the generator receives the evaluator's recommendation after each test, the overall gain, the change in log and Brier scores on applicable assets, the gain over the local model and the number of folds showing improvement. It can then change the component types, interchange source and target, or test a different source position (Fig.~\ref{fig:trace}).

After five tests, the evaluator reviews the set using training diagnostics alone, including comparisons on overlapping targets. We withhold the strategy, testing order, explanations and passages. The evaluator retains at most one position per ordered pair.

We fit retained relationships jointly for each target type, adding their contributions in (\ref{eq:contrast}). We average predictive distributions over combinations of three alternatives per relationship \citep{hoeting1999bayesian}. Prior probabilities are 0.50 for omission, 0.25 for the local term alone and 0.25 for both terms. Model weights use Laplace approximations to the training marginal likelihoods, conditional on the type-level scales estimated under $M_0$. Assets with no applicable relationship retain $M_0$.

\subsection{Engineering review}

The query agent uses the LLM to identify the asset types and source position in a question. Engineers can specify a test identifier to retrieve the exact record. The LLM uses this record to explain the result and suggest a field check. The interface displays the stored score and any verified reference separately from the generated text.

\section{Case Study}
\label{sec:case}

\subsection{Data description}

Across five routes in Great Britain, 10,897 track sections were linked to at least one drainage asset in Network Rail's inventory. Of the 58,791 linked assets of 12 types, 40,689 had a valid service grade (1--5) recorded between 1 January 2021 and 17 November 2023. We evaluated the 26,143 graded assets with a directly connected, graded neighbour of a different type in the same section. Chambers and pipes accounted for 89.4\% of these targets.

\subsection{Engineering manual and retrieval}

We used one LLM (OpenAI, \texttt{gpt-6.2-sol}) for all three roles. The retrieval corpus comprised 226 passages from the 2018 \emph{Drainage Systems Manual} \citep{networkrail2018drainage}. Passages were indexed by module, clause and page without requiring an explicit asset name.

For each query, we combined the top 30 lexical matches from BM25, where available, with the top 30 by cosine similarity of text embeddings (\texttt{text-embedding-3-small}). We used reciprocal rank fusion with constant 60 \citep{cormack2009reciprocal}. The LLM assessed the relevance of up to six passages. Each search returned up to three passages, including applicable sources identified when preparing the candidate summaries.

\subsection{Spatial validation and comparison of strategies}

We divided the railway network into five spatial folds, grouping five-mile blocks that shared a track position, asset or work order. Each fold was reserved in turn for evaluation, with internal cross-validation across the remaining four folds. To evaluate whether interdependencies improve asset condition assessment, we masked the service grades of each target asset in turn and compared the predicted grade distribution with the observed records.

Each outer fold yielded 34--41 eligible hypotheses. The random approach selected five distinct hypotheses uniformly at random. The batch approach proposed all five hypotheses in advance. To control for differences in the initial hypothesis, the agentic approach shared the first batch proposal and selected the remaining four using Bayesian feedback. Both LLM strategies used the same engineering manual. All strategies underwent the same final review.

We repeated the experiment with eight candidate orderings shared across strategies, yielding 40 searches and 200 hypothesis tests per strategy. All selections were fixed before external evaluation. As the spatial partition had been used during development, the comparison remains exploratory.

\subsection{Performance measures}

We evaluated grade reconstruction using the log score for observed grade counts and the Brier score for the probability of grades~4--5 \citep{gneiting2007strictly}. We averaged Brier scores within assets and weighted assets and repetitions equally. Mean log scores are reported in nats per asset and differences in nats per 1,000 assets. Coverage denotes the proportion of assets with the source grades required by at least one retained relationship.

We obtained 95\% percentile intervals from 10,000 paired bootstrap samples by independently resampling spatial groups within folds and candidate orderings across folds, keeping the selected hypotheses and fitted models fixed.

\section{Results}
\label{sec:results}

\subsection{Reconstruction of masked grades}

The agentic approach achieved the best overall performance in reconstructing masked grades, with the highest mean log score and the lowest Brier score (Table~\ref{tab:performance}). Its mean log score exceeded that of the batch approach by 15.40 nats per 1,000 assets (paired 95\% bootstrap interval $[2.48,34.70]$).

The agentic approach also achieved higher coverage (49.18\%) than the batch approach (42.57\%), allowing inspection records from connected assets to inform the assessment of a larger proportion of drainage assets. Of 18,102 ungraded assets, only 1,696 had an eligible graded neighbour. Coverage across all ungraded assets was 4.13\% for the agentic approach and 4.19\% for batch selection.

\begin{table}[!ht]
\centering
\caption{Mean log score (nats per asset) and Brier score for 26,143 masked assets. Coverage is shown separately for these assets and 18,102 ungraded assets.}
\label{tab:performance}
\small
\setlength{\tabcolsep}{2pt}
\begin{tabular*}{\columnwidth}{@{\extracolsep{\fill}}lrrrr@{}}
\toprule
&\multicolumn{2}{c}{Masked grades}&\multicolumn{2}{c}{Coverage (\%)}\\
\cmidrule(lr){2-3}\cmidrule(l){4-5}
Strategy & Log score$\uparrow$ & Brier$\downarrow$ & Masked & Ungraded\\
\midrule
Baseline $M_0$ & $-1.5423$ & 0.07597 & --- & ---\\
Random & $-1.5032$ & 0.06622 & 28.18 & 1.82\\
Batch & $-1.4826$ & 0.06253 & 42.57 & 4.19\\
Agentic & $\mathbf{-1.4672}$ & \textbf{0.05838} & 49.18 & 4.13\\
\bottomrule
\end{tabular*}
\end{table}

\subsection{Effect of Bayesian feedback on hypothesis selection}

The agentic approach achieved higher coverage despite retaining fewer hypotheses than the batch approach (83 versus 91 out of 200). The improvement in log score was particularly pronounced for chambers, with a gain of 31.04 nats per 1,000 chambers (95\% bootstrap interval $[12.42,56.13]$). Although chambers represented 46.4\% of the evaluated assets, they accounted for 94\% of the overall gain. When all 11 target types were weighted equally, the gain fell to 1.74 nats per 1,000 assets (95\% bootstrap interval $[-1.24,5.52]$).

The agentic approach selected pipe grades to assess chambers in 12 of 40 searches, compared with two for batch selection. In seven of the ten searches where only the agentic approach selected this relationship, the generator had previously tested chamber grades as predictors of pipe grades. Fig.~\ref{fig:trace} illustrates how Bayesian feedback led the generator to reconsider the direction of prediction.

\subsection{Engineering review of a selected interdependency}

\begin{figure*}[!ht]
\centering
\includegraphics[width=\textwidth]{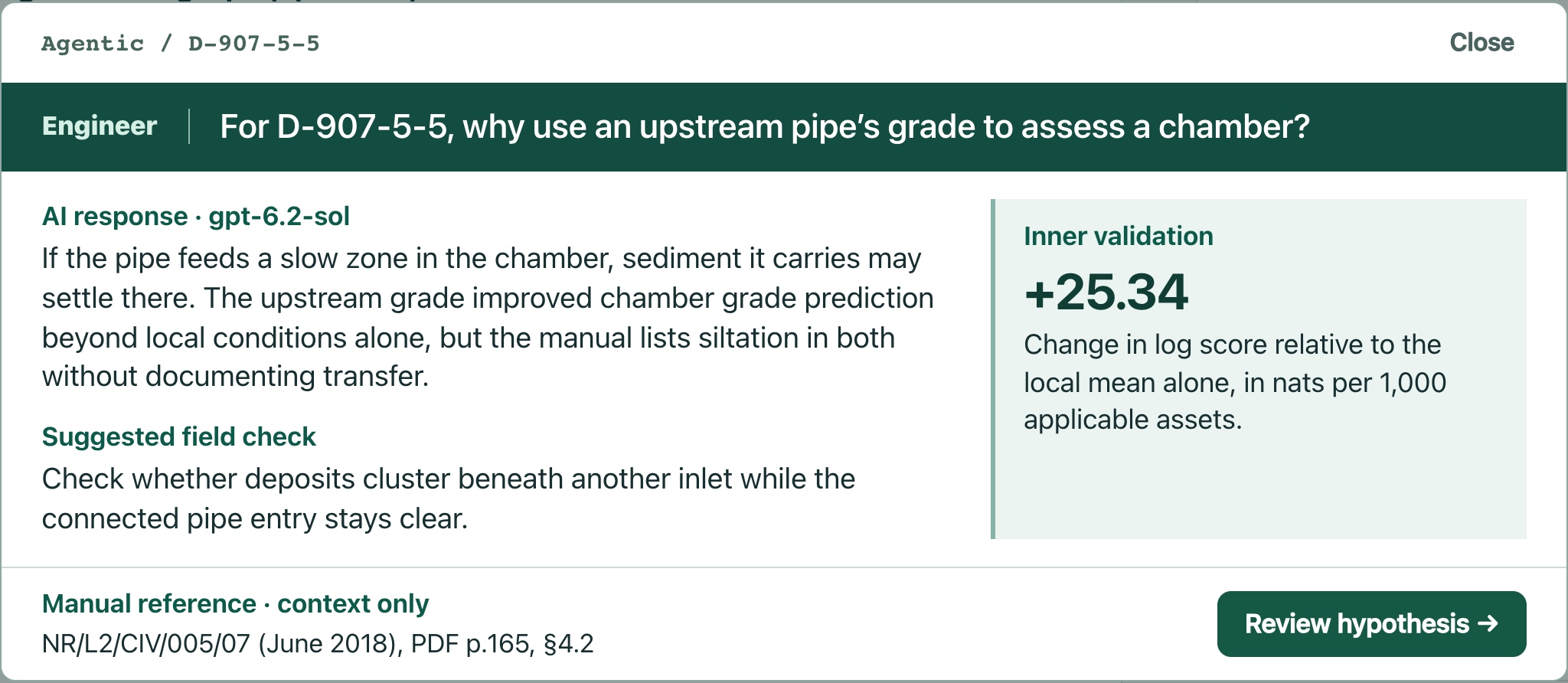}
\caption{Natural language query and response for the selected pipe--chamber relationship, including the Bayesian evaluation, manual reference and suggested field check.}
\label{fig:engineer}
\end{figure*}

Fig.~\ref{fig:engineer} illustrates how an engineer can examine the relationship identified in Fig.~\ref{fig:trace}. We asked the query agent why the condition of an upstream pipe could inform the assessment of a chamber.

The agent identified sediment transport as a potential mechanism and retrieved the corresponding Bayesian evaluation. Incorporating the upstream pipe grade improved the log score by 25.34 nats per 1,000 eligible chambers in internal validation.

The agent also clarified that the engineering manual described siltation in both components without confirming sediment transfer between them. It suggested a field inspection to examine whether sediment originated from another inlet. This example illustrates how engineers can distinguish statistical evidence, documented knowledge and LLM-generated hypotheses.

\section{Discussion}
\label{sec:discussion}

The agentic approach outperformed batch selection in reconstructing masked grades, particularly for chambers. The search histories suggest that Bayesian feedback helped the generator identify connections worth testing in both directions. In all ten searches in which only the agentic approach retained pipe grades for chamber assessment, the batch approach left this relationship untested. This may explain the higher coverage achieved with fewer retained hypotheses.

We demonstrated how the query agent answered an engineering question by linking the validation result to the relevant guidance (Fig.~\ref{fig:engineer}). Such answers could help engineers decide what to verify on site, such as whether sediment entered a chamber through another inlet.

The overall advantage of the agentic approach reflects both the substantial improvement in chamber assessment and the high proportion of chambers in the evaluation sample. The advantage was less certain when all asset types were weighted equally. Further validation on routes with different asset compositions and inspection coverage is needed to establish generalisability.

\section{Conclusions}

We employed Bayesian feedback to guide a large language model in identifying predictive relationships between connected drainage assets. The agentic approach reconstructed masked grades more accurately than batch selection. Future work will extend the framework to interdependencies between drainage and track condition and evaluate whether the query agent helps engineers plan inspections.


\section*{DECLARATION OF GENERATIVE AI AND AI-ASSISTED TECHNOLOGIES IN THE WRITING PROCESS}
During the preparation of this work the author(s) used OpenAI Codex in order to assist with the coding and writing process. After using this tool/service, the author(s) reviewed and edited the content as needed and takes full responsibility for the content of the publication.

\bibliography{amest2027}             
                                                   







\end{document}